\documentclass{article}
\usepackage{ijcai27}
\usepackage{times}
\usepackage{soul}
\usepackage{url}
\usepackage[hidelinks]{hyperref}
\usepackage[utf8]{inputenc}
\usepackage[small]{caption}
\usepackage{graphicx}
\usepackage{amsmath,amsthm,amssymb,amsfonts}
\usepackage{booktabs}
\usepackage[switch]{lineno}
\usepackage{pgfplots}
\usepgfplotslibrary{groupplots}
\pgfplotsset{compat=1.18}
\usepackage{cleveref}
\usepackage{xspace}
\usepackage{multirow}
\usepackage{xr}
\newcommand{\method}{DopplerJEPA\xspace}
\newcommand{\R}{\mathbb{R}}
\newcommand{\sg}{\operatorname{sg}}
\newcommand{\KL}[2]{D_{\mathrm{KL}}\!\left(#1\,\|\,#2\right)}
\newcommand{\unif}{\mathrm{Unif}}

\title{DopplerJEPA: Doppler-Informed Joint-Embedding Predictive Architecture for mmWave-Based Human Pose Estimation}
\author{
Hoang Hai Pham$^{1,2}$,
Shuntian Zheng$^{1}$,
Jiaqi Li$^{1}$,
Xiaoman Lu$^{1}$,
Shuyan Zhang$^{1}$, \\
Sai Gu$^{1}$,
Hesheng Wang$^{2}$,
Yu Guan$^{1}$\\
\affiliations
$^{1}$University of Warwick \quad
$^{2}$Shanghai Jiao Tong University
}
\begin{document}
\maketitle
\begin{abstract}
Millimetre-wave (mmWave) radar offers a promising alternative to cameras for privacy-preserving human sensing, yet accurate 3D human pose estimation remains heavily dependent on costly annotations. We introduce \method, a self-supervised framework that learns radar representations through latent prediction rather than reconstructing noisy radar measurements. Our approach combines Doppler-preserving tokenization with spatial and Doppler prediction tasks to capture spatial structure and motion information. We further introduce Doppler-surprise-guided attention, which uses discrepancies between observed Doppler spectra and predictions from magnitude-only observations as a soft, label-free prior to emphasize potentially informative regions. To support scalable pretraining, we develop a lightweight skeleton-based radar simulator that preserves spatial and Doppler characteristics without detailed human surface modelling, achieving comparable downstream performance to full-mesh simulation at substantially lower cost. 
Experiments on HuPR, mmRadPose, and RT-Pose demonstrate
that DopplerJEPA, combined with our lightweight simulation
pipeline, achieves lower joint position errors than strong
supervised baselines, particularly under limited supervision.

\end{abstract}

\section{Introduction}
\label{sec:intro}

Human pose estimation (HPE) supports applications ranging from healthcare to human--robot interaction. However, camera-based systems are sensitive to lighting and occlusion, and may raise privacy concerns in environments where recording visual appearance is undesirable. Millimetre-wave (mmWave) radar offers a promising alternative, operating independently of lighting while providing spatial and motion measurements without capturing visual appearance. Recent advances have enabled human pose and shape estimation from mmWave radar~\cite{pham2026two,pppr,millimamba,retr,mmdear}, supported by public benchmarks such as HuPR~\cite{hupr}, mmRadPose~\cite{mmRadPose}, and RT-Pose~\cite{rtpose}. Despite this progress, most existing approaches rely heavily on supervised learning, requiring paired radar and pose annotations that are costly to collect.

Self-supervised learning offers a promising way to reduce
this dependence by learning representations from unlabelled
radar observations. However, two challenges hinder scalable
radar pretraining. First, radar measurements depend strongly
on sensor configurations, including antenna geometry, chirp
parameters, and signal processing, limiting the availability
of compatible pretraining data for a given sensing
configuration. Second, radar observations differ fundamentally
from images: human reflections occupy only a small portion
of the range--azimuth plane and are embedded in noise,
clutter, and sensing artefacts, while Doppler spectra encode
motion information complementary to spatial measurements.
Existing self-supervised approaches, such as
MAEPose~\cite{wei2026maepose}, employ masked
autoencoding to reconstruct radar spectrogram
videos without explicitly separating spatial
and Doppler prediction objectives. Moreover,
reconstructing radar measurements may devote
modelling capacity to task-irrelevant signal
variations rather than human structure and motion.
These challenges motivate a radar-specific self-supervised
framework that exploits scalable simulated observations
to learn human structure and motion from limited real data.

To address the representation-learning challenge, we propose \method, a self-supervised framework based on joint-embedding predictive architectures (JEPA)~\cite{ijepa,vjepa}. Rather than reconstructing raw measurements, \method predicts latent representations of withheld radar observations. Specifically, we preserve Doppler spectra within range--azimuth tokens and introduce two complementary predictive tasks. Spatial prediction masks entire spatial regions across a temporal clip, encouraging the model to infer missing structure from the visible context. Doppler prediction removes Doppler-resolved spectral
information while preserving spatial magnitude, requiring
the model to predict full-view latent features from spatial
and temporal context. Together, these objectives encourage
the learning of complementary representations without
directly reconstructing noisy radar measurements.

Beyond representation learning, we introduce Doppler-surprise-guided attention to facilitate downstream pose estimation. Although the pose encoder already processes Doppler-aware features, learning to identify informative regions from limited pose annotations can be challenging. Conventional indicators based on signal energy or motion magnitude do not necessarily reflect where additional Doppler cues may be useful. We therefore explore Doppler predictability as an alternative, label-free criterion for attention guidance. Specifically, we measure discrepancies between observed Doppler spectra and predictions from magnitude-only observations, using the resulting surprise scores as a soft attention prior. This encourages the pose encoder to consider potentially complementary motion cues while retaining the full spatial context.

To overcome the limited availability of sensor-compatible
real observations, we leverage both real and simulated radar
data within a unified self-supervised pretraining framework.
Existing physics-based approaches commonly rely on detailed
human meshes and ray tracing, introducing substantial
computational overhead~\cite{lai2026radarllm,rf-genesis,guo2026mmsimprior}.
We investigate whether such fine-grained human surface
modelling is necessary for effective radar representation
learning. To this end, we develop a lightweight simulator
that replaces detailed human meshes with sparse point
reflectors distributed along the skeleton, preserving
articulated motion and its associated Doppler characteristics
while retaining scene geometry and radar signal formation.
Despite its simplified human representation, the simulator
achieves comparable downstream accuracy to full-mesh
simulation at substantially lower computational cost.

Our contributions are summarised as follows:
\begin{itemize}
    \item \textbf{Doppler-aware predictive learning.}
We propose DopplerJEPA, a self-supervised framework that
learns structural and motion-related representations from
real and simulated radar observations through complementary
spatial and Doppler prediction objectives.

    \item \textbf{Doppler-surprise-guided attention.} We derive a motion-aware attention prior from self-supervised Doppler prediction to emphasise informative radar regions during downstream pose estimation, without requiring additional pose annotations to compute the prior.

    \item \textbf{Efficient motion-preserving simulation.}
We investigate the simulation fidelity required for
self-supervised radar pretraining and demonstrate that
lightweight skeleton-based simulation achieves comparable
downstream accuracy to mesh-based simulation at
approximately $6\times$ lower generation time.

    \item \textbf{Extensive experimental validation.}
Experiments on three public benchmarks demonstrate that
DopplerJEPA with simulated pretraining reduces joint
position errors compared with existing methods, particularly
under limited supervision. Additional analyses validate the
effectiveness of individual components and pretraining strategies.
\end{itemize}

\section{Related Work}

\subsection{Self-supervised Representation Learning}

Masked autoencoders (MAE) have demonstrated the effectiveness of self-supervised learning by reconstructing masked regions of images~\cite{mae} and videos~\cite{tong2022videomae}. However, reconstructing raw observations may require modelling low-level details that are less relevant to downstream tasks. Joint-embedding predictive architectures (JEPA)~\cite{ijepa,vjepa} address this limitation by predicting latent representations of masked regions rather than reconstructing the original input.

Predictive self-supervised learning has shown promise
in RF-based human sensing~\cite{li2022unsupervised}.
Recent JEPA-based approaches include
WiFi-JEPA~\cite{wifi-jepa} for WiFi pose estimation and
mmJEPA-ECG~\cite{mmjepa-ecg} for contactless cardiac
sensing. Motivated by the joint spatial and motion
structure of mmWave radar observations, our work
develops complementary spatial and Doppler prediction
objectives.

\subsection{mmWave-based Human Pose Estimation}

Early radio-based human pose estimation methods, such as RF-Pose~\cite{rf-pose}, demonstrated the feasibility of recovering human skeletons from wireless signals. Subsequent mmWave approaches estimate body joints~\cite{rtpose,millimamba} or meshes~\cite{m4human}, primarily relying on spatial radar representations and temporal modelling. However, Doppler signatures provide complementary motion information that is often underutilised or directly fused with spatial features without accounting for their distinct characteristics. Recent works have increasingly recognised this distinction: MVDoppler-Pose~\cite{choi2025mvdoppler} integrates spatial and Doppler modalities, while PULSE~\cite{doppler} explicitly exploits Doppler as motion prompts to improve pose accuracy and temporal stability.

Most approaches rely on paired radar and pose
annotations, while RAPTR~\cite{raptr} reduces annotation
requirements through weak supervision.
MAEPose~\cite{wei2026maepose} explores self-supervised
pretraining through masked reconstruction of mmWave
spectrogram videos. DopplerJEPA instead incorporates
Doppler into predictive representation learning and
derives a label-free attention prior for downstream
pose estimation.

\subsection{Simulation for Radar Representation Learning}

Previous works have synthesised radar observations from
videos~\cite{vid2doppler} or through generative methods
supported by physical simulation~\cite{rf-genesis}.
More recent approaches, such as
RadarLLM~\cite{lai2026radarllm} and
mmSimPrior~\cite{guo2026mmsimprior}, employ detailed
human meshes and geometric reflection modelling.
While these methods aim to improve simulation fidelity,
detailed surface modelling introduces substantial
computational overhead.

For self-supervised representation learning, however,
the level of physical fidelity required to learn
transferable spatial and motion representations remains
less understood. Since articulated motion determines
the trajectories of human reflectors and their associated
Doppler variations, we hypothesise that a simplified
human representation may be sufficient for effective
pretraining. This motivates our skeleton-based simulator,
which preserves articulated motion and radar signal
formation while reducing the cost of human reflection
modelling.
\begin{figure}
    \centering
    \includegraphics[width=\linewidth]{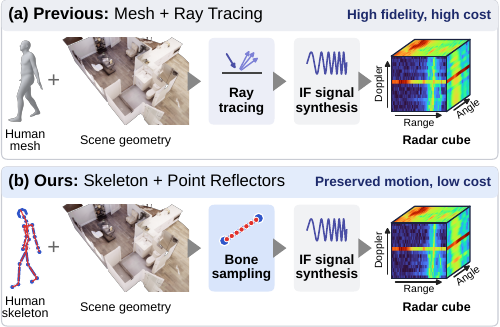}
\caption{\textbf{Comparison of radar simulation pipelines.}
(a) Mesh-based simulation ray-traces detailed human
surfaces. (b) Our approach uses sparse skeletal
point reflectors. Both radar cubes are generated under identical
conditions and displayed on a common colour scale. Both preserve
similar spatial and Doppler characteristics,
while differing in fine-scale body reflections.}
\label{fig:pipeline}
    \label{fig:sim}
\end{figure}

\begin{figure*}[t]
    \centering
    \includegraphics[width=0.95\textwidth]{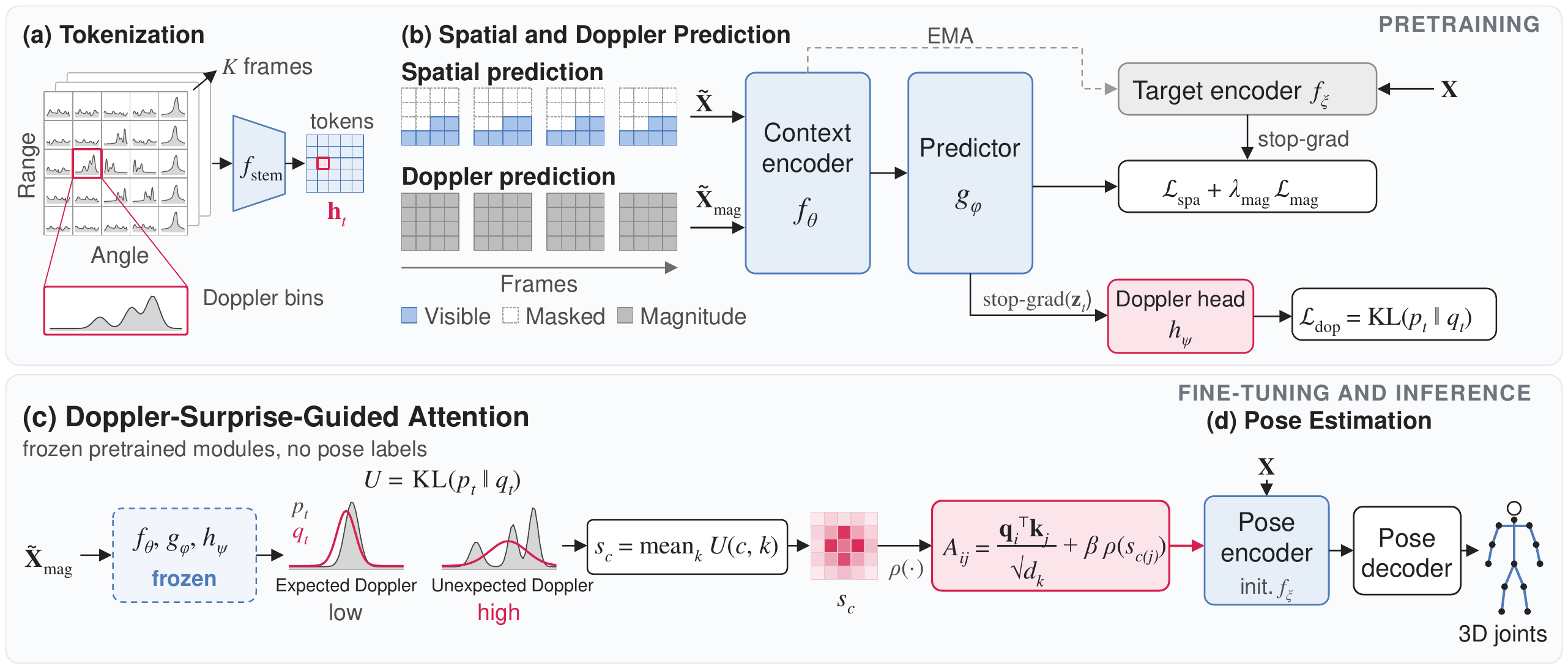}
    \caption{\textbf{Overview of \method.} (a)~A mask-aware convolutional stem maps each spatial
region and its full Doppler spectrum to a token. (b)~Spatial prediction masks cells across all frames, and Doppler prediction removes the Doppler dimension; both predict features of the EMA target encoder $f_\xi$, and a Doppler head $h_\psi$ learns to predict Doppler profiles from magnitude-only features. (c)~At fine-tuning and inference, the frozen modules give a Doppler surprise score $s_c$ per cell, used as an attention prior without pose labels. (d)~The pose encoder, initialised from $f_\xi$, predicts 3D joints under this prior.}
\label{fig:overview}
    \label{fig:overview}
\end{figure*}

\section{Motion-Preserving Radar Simulation}
\label{sec:simulation}

Rather than maximising the physical fidelity of
individual radar observations, our objective is to
generate diverse observations that retain spatial
and motion characteristics relevant to representation
learning.
To this end, we approximate human reflections using
sparse skeletal reflectors while retaining scene
geometry and radar signal formation.
As demonstrated in Section~5.3, this simplification
achieves comparable downstream performance to
mesh-based simulation at substantially lower
computational cost.

\subsection{Diverse Scene Generation}

We generate diverse radar scenes by varying environments, sensor viewpoints, human configurations, and motions. We use Replica~\cite{straub2019replica} for static scene geometry and sample articulated human motions from HDM05~\cite{hdm05}, represented through AMASS SMPL fits~\cite{mahmood2019amass}. Human subjects are placed at varying positions and orientations, producing radar observations with diverse spatial arrangements and Doppler characteristics.

\subsection{Skeleton-based Reflection Modelling}

Conventional mesh-based simulation models human reflections through ray tracing over detailed body surfaces. As the human body moves, its geometry and visibility change, requiring repeated ray--surface intersection and reflection computations at considerable computational cost.

We instead approximate each person using sparse point
reflectors distributed along the skeletal bones.
These reflectors follow articulated joint trajectories,
preserving body motion and its associated Doppler
characteristics without detailed surface modelling.
Their reflection amplitudes account for body-part
dimensions, propagation distance, and antenna gain,
with a global scale calibrated against mesh-based
simulation.

Our simplification is limited to the dynamic human representation. We retain static scene geometry and use Mitsuba~3~\cite{Mitsuba3} to generate environmental reflections, while omitting explicit occlusion computations for human reflectors. This reduces simulation complexity while preserving articulated motion and its associated Doppler phase evolution without detailed human surface modelling. Figure~\ref{fig:pipeline} compares the resulting radar
observations under identical conditions. The skeleton
preserves the spatial location and Doppler extent of
the human return, while producing less detailed
reflection patterns. Further analysis and implementation details are provided in Supplementary Section~\ref{sec:supp_sim}.

\subsection{Raw-signal Synthesis}

An FMCW radar transmits frequency-modulated chirps and records reflected signals across its receiving antennas. Processing these signals along the range, antenna, and chirp dimensions produces Range--Angle--Doppler (RAD) tensors, encoding reflection strength across distance, direction, and radial velocity.

We synthesise complex radar signals using the antenna geometry and chirp timing of a time-division-multiplexed (TDM) MIMO radar. Following the standard dechirped FMCW signal
model~\cite{patole2017automotive,richards2005fundamentals}, for
transmitter $i$, receiver $j$, chirp loop $k$, and ADC sample
$\nu$, the human reflection signal is
\begin{equation}
s^{\mathrm{body}}_{ijk}[\nu]
=
\sum_n a_n(t_{ki})
e^{j2\pi\left(
f_0\tau_{n,ijk}
+\kappa\tau_{n,ijk}t_\nu
-\frac{1}{2}\kappa\tau_{n,ijk}^2
\right)},
\end{equation}
where the propagation delay of reflector $n$ is
\begin{equation}
\tau_{n,ijk}
=
\frac{
\|\mathbf p_n(t_{ki})-\mathbf x_i^{\mathrm{tx}}\|
+
\|\mathbf p_n(t_{ki})-\mathbf x_j^{\mathrm{rx}}\|
}{c_0}.
\end{equation}
Here, $\mathbf p_n(t_{ki})$ denotes the position of reflector $n$ at chirp time $t_{ki}$, while $\mathbf x_i^{\mathrm{tx}}$ and $\mathbf x_j^{\mathrm{rx}}$ denote the transmitter and receiver positions. The coefficient $a_n(t_{ki})$ combines reflector strength, propagation loss, and antenna gain; $f_0$ is the chirp start frequency, $\kappa$ the chirp slope, and $c_0$ the speed of light.

Using zero-based indices, the timing is
\begin{equation}
t_{ki}=t_{\mathrm{start}}+kT_{\mathrm{loop}}+iT_c,
\qquad
t_\nu=t_{\mathrm{ADC}}+\frac{\nu}{f_s},
\end{equation}
where $k$, $i$, and $\nu$ index chirp loops,
transmitters, and ADC samples, respectively.
Here, $T_c=T_{\mathrm{idle}}+T_{\mathrm{ramp}}$
is the chirp duration (idle plus ramp),
$T_{\mathrm{loop}}=N_{\mathrm{tx}}T_c$ is the
loop duration for $N_{\mathrm{tx}}$ transmitters,
$t_{\mathrm{start}}$ is the frame start,
$t_{\mathrm{ADC}}$ the ADC sampling offset,
and $f_s$ the sampling frequency.
Reflector positions are evaluated at each chirp
start, assuming negligible intra-chirp motion.

The complete signal combines human and static background reflections:
\begin{equation}
s_{ijk}[\nu]
=
s^{\mathrm{body}}_{ijk}[\nu]
+s^{\mathrm{bg}}_{ij}[\nu].
\end{equation}
Background reflections are synthesised using the same signal model, precomputed for each scene placement and Tx--Rx pair, and reused across chirps. Finally, we add independent complex Gaussian receiver noise and apply the dataset-specific radar processing pipeline:
\begin{equation}
X=\mathcal P_D(s+w),
\qquad
w_{ijk}[\nu]\overset{\mathrm{i.i.d.}}{\sim}
\mathcal{CN}(0,\sigma^2).
\end{equation}
Here, $\mathcal P_D$ denotes the radar processing pipeline for dataset $D$, and $\sigma$ is sampled per sequence from a range calibrated on real recordings. This produces simulated and real radar observations in a consistent representation for self-supervised pretraining.

\section{\method}

\subsection{Tokenization}
\label{sec:tokens}

Given a radar clip
$\mathbf X\in\R^{K\times H\times W\times D}$,
we partition each range--azimuth plane into a
$G_H\times G_W$ grid of spatial cells.
Rather than treating Doppler bins as separate tokens,
we employ a frame-wise convolutional stem
$f_{\mathrm{stem}}$ to aggregate spatial and Doppler
information into token features:
\begin{equation}
\mathbf Z_k=f_{\mathrm{stem}}(\mathbf X[k])
\in\R^{G_H\times G_W\times d_h},
\qquad
\mathbf h_t=\mathbf Z_k[c]+\mathbf e_t, 
\label{eq:stem}
\end{equation}
where $c\in\mathcal G=\{1,\dots,G_H\}\times\{1,\dots,G_W\}$
indexes spatial cells, $k\in\mathcal K=\{1,\dots,K\}$
indexes frames, $t=(c,k)$ indexes the token at cell $c$
and frame $k$, and $\mathbf e_t$ denotes the
spatiotemporal position embedding. Unlike linear patch
projection, the convolutional stem captures local
context through overlapping receptive fields while
retaining Doppler information within each token.

For later use, we define the observed Doppler profile
of each cell by aggregating its spectrum over the
corresponding range--azimuth pixels:
\begin{equation}
p_t(d)=
\frac{\sum_{(u,v)\in c}\mathbf X[k,u,v,d]}
{\sum_{d'}\sum_{(u,v)\in c}\mathbf X[k,u,v,d']},
\qquad p_t\in\Delta^{D-1}.
\label{eq:profile}
\end{equation}

Here, $p_t\in\Delta^{D-1}$ is the normalised
Doppler distribution, where $\Delta^{D-1}$
denotes the probability simplex over $D$
Doppler bins.

\subsection{Spatial and Doppler Prediction}
\label{sec:local}

We adopt a joint-embedding predictive architecture
(JEPA)~\cite{ijepa,vjepa}. A context encoder
$f_\theta$ processes a partially observed view
$\tilde{\mathbf X}$, while a predictor $g_\phi$
estimates the latent features of target tokens
$\mathcal M\subseteq\mathcal G\times\mathcal K$.  % CHANGED
The targets are provided by an
exponential-moving-average (EMA) encoder $f_\xi$:
\begin{equation}
\mathcal L=\ell\!\left(
g_\phi(f_\theta(\tilde{\mathbf X}),\mathcal M),
\sg[f_\xi(\mathbf X)_{\mathcal M}]
\right),
\label{eq:pass}
\end{equation}
where $\sg$ stops gradients and $\ell$ denotes
the smooth-$\ell_1$ loss over normalised target features.

\paragraph{Spatial prediction.}
We mask rectangular spatial blocks consistently
across all frames, forming spatial tubes
$\mathcal M_{\mathrm{spa}}=\mathcal C\times\mathcal K$,
where $\mathcal C\subset\mathcal G$ is the set of
masked cells.  % CHANGED: C defined
Since overlapping convolutional receptive fields
could leak masked information into visible tokens,
we adopt a mask-aware convolutional stem~\cite{spark}
to ensure that the context encoder observes only
visible regions. The predictor then recovers the
latent features of masked regions from the remaining
spatial and temporal context.

\paragraph{Doppler prediction.}
We construct a magnitude-only view
$\tilde{\mathbf X}_{\mathrm{mag}}$ by averaging
the Doppler spectrum at each range--azimuth location
and repeating the resulting magnitude across
Doppler bins. This removes Doppler-resolved
information while preserving spatial magnitude.
The model predicts the features of all tokens,
$\mathcal{M}_{\mathrm{mag}} = \mathcal{G} \times \mathcal{K}$,
using targets obtained from the full Doppler-resolved
observations. This encourages the model to exploit spatial
and temporal cues that are predictive of the full-view
representations.

Both tasks share the context encoder and predictor.
Let $\mathcal L_{\mathrm{spa}}$ and
$\mathcal L_{\mathrm{mag}}$ denote the latent
prediction losses for the masked spatial view
and the magnitude-only view, respectively,
each computed using Eq.~(8) over its corresponding
target tokens. The combined objective is
\begin{equation}
\mathcal L_{\mathrm{JEPA}}
=
\mathcal L_{\mathrm{spa}}
+
\lambda_{\mathrm{mag}}\mathcal L_{\mathrm{mag}},
\end{equation}
where $\lambda_{\mathrm{mag}}$ balances the two
predictive objectives.

\subsection{Doppler-Surprise-Guided Attention}
\label{sec:budget}

Although the pose encoder already processes Doppler-aware
features, learning to identify informative regions from
limited pose annotations remains challenging.
Conventional indicators, such as signal energy and motion
magnitude, emphasise strong reflections or pronounced
motion, but do not account for whether Doppler observations
provide information beyond spatial magnitude.
We therefore explore Doppler predictability as a
complementary criterion for attention guidance.
Specifically, we measure the discrepancy between observed
Doppler spectra and predictions from magnitude-only
observations, using this discrepancy as a proxy for
potentially complementary motion information.

\paragraph{Doppler surprise estimation.}
We estimate Doppler surprise by predicting the observed
Doppler spectrum from magnitude-only features. Specifically,
a lightweight head $h_\psi$ predicts the Doppler distribution
$q_t$ from the magnitude-only predictor feature $z_t$:
\begin{equation}
q_t=\mathrm{softmax}\,h_\psi(\sg[z_t]).
\label{eq:head}
\end{equation}
The head is trained to match the observed Doppler
distribution $p_t$ by minimising
\begin{equation}
\mathcal L_{\mathrm{dop}}
=
\frac{1}{|\mathcal T|}
\sum_{t\in\mathcal T}
D_{\mathrm{KL}}(p_t\|q_t),
\end{equation}
where $\mathcal T=\mathcal G\times\mathcal K$
denotes the set of spatiotemporal tokens.
The stop-gradient operation ensures that this auxiliary loss trains only the Doppler prediction head, which is subsequently used to compute the attention prior during fine-tuning and inference.

We define Doppler surprise as
$U(t)=D_{\mathrm{KL}}(p_t\|q_t)$.
Since each token $t=(c,k)$ corresponds to spatial
cell $c$ and frame $k$, we average surprise across
frames to obtain a spatial attention score:
\begin{equation}
s_c=\frac{1}{K}\sum_{k=1}^{K}U(c,k).
\label{eq:share}
\end{equation}
Higher scores indicate Doppler patterns that are
more difficult to predict from magnitude-only
observations, potentially revealing complementary
motion cues. The overall pretraining objective is
\begin{equation}
\mathcal L
=
\mathcal L_{\mathrm{JEPA}}
+
\mathcal L_{\mathrm{dop}},
\end{equation}

\paragraph{Surprise-guided attention.}
We incorporate Doppler surprise as a soft attention
prior rather than explicitly selecting spatial regions.
Let $\rho$ denote normalisation of
the spatial surprise scores to $[0,1]$ within each
input window. We modify the attention logits as
\begin{equation}
A_{ij}=
\frac{\mathbf q_i^\top\mathbf k_j}{\sqrt{d_k}}
+\beta\,\rho(s_{c(j)}),
\label{eq:bias}
\end{equation}
where $c(j)$ denotes the spatial cell of key token
$j$, and $\beta$ controls the prior strength.
This biases attention towards regions with potentially
complementary Doppler information while allowing
learned attention to exploit all radar observations.

\subsection{Fine-tuning}
\label{sec:finetune}

For downstream human pose estimation, we initialise
the pose encoder from the pretrained target encoder
and attach a deformable cross-attention pose
decoder~\cite{petr}. During fine-tuning and inference,
the frozen magnitude-only prediction modules compute
Doppler surprise from each input clip, providing
attention guidance without additional pose annotations.
We use a lower learning rate for the pretrained
encoder than for the newly initialised decoder to
preserve the learned representations during adaptation.

\begin{table*}[t]
\centering
\small
\setlength{\tabcolsep}{9pt}
\begin{tabular}{@{}l cc cc cc@{}}
\toprule
& \multicolumn{2}{c}{HuPR}
& \multicolumn{2}{c}{mmRadPose}
& \multicolumn{2}{c}{RT-Pose} \\
\cmidrule(lr){2-3}
\cmidrule(lr){4-5}
\cmidrule(l){6-7}
\textbf{Method}
& \textbf{MPJPE $\downarrow$}
& \textbf{PA-MPJPE $\downarrow$}
& \textbf{MPJPE $\downarrow$}
& \textbf{PA-MPJPE $\downarrow$}
& \textbf{MPJPE $\downarrow$}
& \textbf{PA-MPJPE $\downarrow$} \\
\midrule
\multicolumn{7}{@{}l}{\emph{Supervised Methods}} \\
HRRadarPose~\cite{rtpose}
& 61.8 & 60.4 & 84.9 & 69.8 & 199.8 & 106.4 \\
RETR~\cite{retr}
& 61.6 & 59.2 & 80.0 & 69.6 & 207.9 & 106.3 \\
CPFormer~\cite{chen2025cpformer}
& 60.3 & 58.8 & 79.9 & \underline{61.7} & 214.9 & 108.4 \\
PULSE~\cite{doppler}
& 56.7 & 53.2 & 76.2 & 65.3 & 190.4 & \textbf{91.1} \\
milliMamba~\cite{millimamba}
& \underline{44.3} & 42.0
& 74.3 & 62.0
& \underline{181.0} & 99.9 \\
\midrule
\multicolumn{7}{@{}l}{\emph{Self-Supervised Methods}} \\
MAEPose~\cite{wei2026maepose} (real)
& 61.1 & 59.9 & 74.8 & 62.9 & 239.3 & 96.7 \\
\textbf{\method (real)}
& 45.5 & \underline{41.6}
& \underline{72.5} & 62.8
& 192.2 & 100.5 \\
\textbf{\method (sim+real)}
& \textbf{41.0} & \textbf{36.7}
& \textbf{65.8} & \textbf{55.6}
& \textbf{178.2} & \underline{93.0} \\
\bottomrule
\end{tabular}
\caption{\textbf{Comparison with existing methods}
on HuPR, mmRadPose, and RT-Pose using 100\%
of the labelled training data. We report test-set
MPJPE and PA-MPJPE (mm, lower is better). Real and sim+real
denote pretraining on real data only and combined simulated
and real data, respectively.
Best results are in \textbf{bold} and second-best results
are \underline{underlined}.}
\label{tab:main}
\end{table*}

\section{Experiments}
\label{sec:experiments}

\subsection{Experimental Setup}
\label{sec:exp_setup}

\subsubsection{Datasets and Evaluation Protocol}

We evaluate \method on three public mmWave-based human pose estimation benchmarks: HuPR~\cite{hupr}, mmRadPose~\cite{mmRadPose}, and RT-Pose~\cite{rtpose}. These datasets cover diverse radar configurations, human activities, and sensing environments. To assess label efficiency, we additionally evaluate with 10\%, 25\%, and 50\% of the labelled training data, while keeping the validation and test sets fixed. This setting evaluates learning under limited availability
of both real recordings and pose annotations, using
simulation as an additional source of pretraining data. We report mean per-joint position error (MPJPE) as the
primary metric, alongside Procrustes-aligned MPJPE
(PA-MPJPE), in millimetres. Further dataset and protocol
details are provided in Supp.~\ref{sec:sup_dataset}.

\paragraph{Compared Methods.}
We compare \method against five supervised radar-based
HPE methods: HRRadarPose~\cite{rtpose}, RETR~\cite{retr},
CPFormer~\cite{chen2025cpformer}, PULSE~\cite{doppler},
and milliMamba~\cite{millimamba}, as well as a recent
self-supervised approach, MAEPose~\cite{wei2026maepose}.
As these methods employ different preprocessing pipelines
and input representations, we retrain all methods under
a common single-view Range--Angle--Doppler setting
with $K=9$ frames.
Where necessary, we adapt their input modules while
preserving their core feature extraction and modelling
strategies. This ensures consistent sensing conditions,
although the resulting numbers are not directly
comparable to published results.
Adaptation details are provided in Supp.~\ref{sec:sup_apdaption}.

\paragraph{Implementation Details.}

We use nine-frame radar clips and a four-layer ViT encoder (128-d,
four heads) with $4\times4$ range--azimuth tokens that retain all
Doppler bins; the predictor has two transformer layers. Pretraining
masks 60\% of spatial cells for spatial prediction and removes
Doppler for magnitude-only prediction
($\lambda_{\mathrm{mag}}=0.5$). For each benchmark and label fraction, we pretrain using
AdamW for 15 epochs on 300K simulated samples together
with the corresponding subset of real recordings, without
using their pose annotations. For fine-tuning, a two-layer
deformable pose decoder is trained for 15 epochs with Adam
(learning rate $3\times10^{-4}$, scaled by 0.3 for the encoder).
The attention prior uses $\beta=2$ with rank-normalised surprise
scores. Full details are in Supp~\ref{sec:supp_imp}.

\begin{figure}[t]
\centering
\includegraphics[width=0.8\columnwidth]{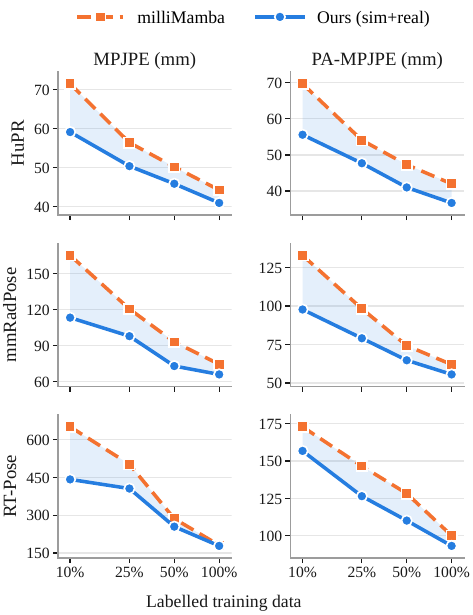}
\caption{\textbf{Label efficiency experiments.}
Test MPJPE (left) and PA-MPJPE (right) under
different proportions of labelled training data.
The shaded region indicates the performance gap
between our method and milliMamba.}
\label{fig:label_efficiency}
\end{figure}

\subsection{Comparison with Existing Methods}
\label{sec:main_results}

As shown in Table~\ref{tab:main}, \method pretrained on real
and simulated radar data achieves the lowest MPJPE across
all three benchmarks and the lowest PA-MPJPE on HuPR and
mmRadPose. While real-only pretraining achieves competitive
performance, incorporating simulated data consistently
reduces errors across all three benchmarks. RT-Pose additionally
requires person localisation, contributing to higher MPJPE.
Further efficiency analysis and single-/multi-person
performance breakdowns are provided in Supp.~\ref{sec:sup_efficiency}
and~\ref{sec:sup_rtpose_breakdown}, respectively.

Figure~\ref{fig:label_efficiency} compares \method and
milliMamba across label fractions. With 10\% labels,
\method reduces MPJPE by 17.2\%, 31.5\%, and 32.1\% on
HuPR, mmRadPose, and RT-Pose, respectively, and outperforms
PULSE by 20.4\% on RT-Pose. However, all evaluated methods
remain worse than the mean-pose baseline in PA-MPJPE on
RT-Pose at this label fraction. With 25\% labels, \method
surpasses this baseline, whereas milliMamba does not
(Supp.~E).

To assess the effectiveness of predictive pretraining
over direct supervised learning with simulation, we
also train milliMamba with simulated observations
(Supp.~F.2). With 10\% labelled data, DopplerJEPA achieves
8.4\% and 12.8\% lower MPJPE on HuPR and mmRadPose,
respectively. With full annotations, simulation benefits
our pretraining but not direct supervised training on
these two benchmarks.

\begin{table}[t]
\centering
\small
\setlength{\tabcolsep}{3pt}
\resizebox{\linewidth}{!}{%
\begin{tabular}{l|cc|cc|cc}
\toprule
\textbf{Variant}
& \multicolumn{2}{c|}{\textbf{HuPR}}
& \multicolumn{2}{c|}{\textbf{mmRadPose}}
& \multicolumn{2}{c}{\textbf{RT-Pose}} \\
& MPJPE & PA-MPJPE
& MPJPE & PA-MPJPE
& MPJPE & PA-MPJPE \\
\midrule
Standard JEPA (real)
& 72.2 & 70.0
& 190.7 & 162.6
& 668.1 & 166.2 \\
+ Simulation
& 66.8 & 62.5
& 138.8 & 105.2
& 518.1 & 163.6 \\
+ Doppler-masked pred.
& 62.9 & 59.5
& 123.5 & 100.6
& 474.9 & 159.4 \\
+ Surprise prior
& \textbf{59.1} & \textbf{55.6}
& \textbf{113.3} & \textbf{97.8}
& \textbf{441.6} & \textbf{156.8} \\
\bottomrule
\end{tabular}%
}
\caption{\textbf{Progressive ablation of DopplerJEPA}
across three benchmarks with 10\% labelled data.
Each row cumulatively introduces one component.
All variants after introducing simulation use identical
pretraining data, isolating the effects of Doppler
prediction and surprise-guided attention.}
\label{tab:progressive_ablation}
\end{table}

\subsection{Ablation Studies}
\label{sec:effectjepa}

In this section, we evaluate the effectiveness of the key components of \method, including simulated pretraining, Doppler prediction, and Doppler-surprise-guided attention. Additional ablations, including supervised training,
simulation dataset size, individual simulation components,
and comparisons of pretraining strategies, are provided
in Supp.~\ref{sec:sup_ablation}.

\paragraph{Progressive Component Analysis.}
We investigate the contributions of simulated pretraining
data and Doppler-aware learning by progressively introducing
simulation, Doppler prediction, and surprise-guided attention
to standard JEPA pretrained on real radar recordings.
As shown in Table~\ref{tab:progressive_ablation}, simulated
pretraining improves performance across all three benchmarks.
Under identical pretraining data, Doppler prediction further
reduces MPJPE by 3.9, 15.3, and 43.2\,mm on HuPR,
mmRadPose, and RT-Pose, respectively. Its benefits also hold
with mesh-based simulation and temporal prediction
(Supp.~F.5 and F.11). Surprise-guided attention increases
these reductions to 7.7, 25.5, and 76.5\,mm, respectively,
demonstrating gains beyond increasing the pretraining data volume.

\begin{table}[t]
\centering
\small
\setlength{\tabcolsep}{3pt}
\resizebox{\linewidth}{!}{%
\begin{tabular}{l|cc|cc}
\toprule
\multirow{2}{*}{\textbf{Pretraining Source}}
& \multicolumn{2}{c|}{\textbf{HuPR}}
& \multicolumn{2}{c}{\textbf{mmRadPose}} \\
\cmidrule(lr){2-3}
\cmidrule(lr){4-5}
& MPJPE & PA-MPJPE
& MPJPE & PA-MPJPE \\
\midrule
None (scratch)
& 70.2 & 68.3 & 176.6 & 150.5 \\
Real only
& 66.1 & 63.5 & 166.3 & 124.6 \\
Mesh simulation only
& \textbf{62.3} & \textbf{59.1} & 140.9 & 115.9 \\
Skeleton simulation only
& 62.5 & 59.6 & \textbf{135.1} & \textbf{114.3} \\
\bottomrule
\end{tabular}%
}
\caption{\textbf{Effect of pretraining data sources}
on HuPR and mmRadPose with 10\% labelled data.
All pretrained variants use matched sample counts
within each dataset ($\sim$139K for HuPR and
$\sim$134K for mmRadPose).
Real-only pretraining uses the entire unlabelled
training split, while simulation-only pretraining
uses no real data.}
\label{tab:sim_pretrain}
\end{table}

\paragraph{Effect of Pretraining Data Sources.}
We compare training from scratch with the full \method
pretrained on real-only, mesh-simulated, or skeleton-simulated
data, using matched sample counts for the pretrained variants
(Table~\ref{tab:sim_pretrain}).
Both simulation variants outperform real-only
pretraining on HuPR and mmRadPose. Despite its
simpler human representation, skeleton-based
simulation achieves comparable or better downstream
accuracy than full-mesh simulation, while generating
300K samples in approximately 40 minutes versus
4--5 hours on an RTX 3060.
These results indicate that preserving spatial structure
and articulated motion is sufficient for effective
self-supervised radar pretraining in the evaluated
settings, without requiring detailed human surface
modelling.

\paragraph{Effect of Attention Guidance.}
We compare Doppler surprise with five alternative attention
priors: signal energy ($E$), non-zero Doppler energy
($E_{\mathrm{dop}}$), spectral information ($I$), expected
absolute radial velocity ($V$), and mean-spectrum divergence
($M$). While $E$ and $E_{\mathrm{dop}}$ measure reflection
strength and Doppler activity, $I=\KL{p_t}{\unif}$ measures
spectral concentration, $V$ measures motion magnitude, and
$M=\KL{p_t}{\bar{p}}$ measures spectral rarity relative to
the mean Doppler distribution $\bar{p}$ of the pretraining data.
As shown in Table~\ref{tab:guidance_ablation}, only Doppler
surprise improves over the no-prior baseline, reducing MPJPE
by 3.8\,mm in this run and $3.1 \pm 0.6$\,mm across three
fine-tuning seeds. Its lower error compared with $M$
($60.6 \pm 1.4$ vs.\ $65.3 \pm 0.4$\,mm) highlights the
benefit of conditional prediction over a fixed Doppler
reference. Shuffling surprise scores within the same range
bands and energy quartiles eliminates the gain over no prior (Supp.~F.8).
Doppler surprise further outperforms $E$ and $V$ across
all tested prior strengths $\beta\in\{1,2,4\}$ (Supp.~F.7).

\begin{table}[t]
\centering
\small
\setlength{\tabcolsep}{6pt}
\begin{tabular}{lcc}
\toprule
\textbf{Attention Guidance}
& \textbf{MPJPE}
& \textbf{PA-MPJPE} \\
\midrule
Without attention prior & 62.9 & 59.5 \\
Signal energy ($E$) & 63.2 & 60.2 \\
Spectral information ($I$) & 67.5 & 65.5 \\
Non-zero Doppler energy ($E_{\mathrm{dop}}$)
& 64.6 & 61.8 \\
Expected absolute radial velocity ($V$)
& 63.7 & 60.5 \\
Mean-spectrum divergence ($M$)
& 64.9 & 62.3 \\
Doppler surprise ($U$, ours)
& \textbf{59.1} & \textbf{55.6} \\
\bottomrule
\end{tabular}
\caption{\textbf{Ablation of attention-guidance strategies}
on HuPR with 10\% labelled training data.}
\label{tab:guidance_ablation}
\end{table}

\paragraph{Analysis of Doppler Surprise.}
Doppler surprise achieves strong separation of body regions
from background and static clutter, while maintaining balanced
ranking between moving limbs and the torso. In contrast,
energy-based indicators tend to favour the torso.
Joint-level analysis further shows that the largest improvements
occur at highly articulated regions, particularly the wrists,
hands, and elbows (Supp.~\ref{sec:sup_joint_analysis}).

\begin{table}[t]
\centering
\small
\setlength{\tabcolsep}{3pt}
\resizebox{\linewidth}{!}{%
\begin{tabular}{l|cc|cc|cc}
\toprule
\textbf{Method}
& \multicolumn{2}{c|}{\textbf{HuPR}}
& \multicolumn{2}{c|}{\textbf{mmRadPose}}
& \multicolumn{2}{c}{\textbf{RT-Pose}} \\
& MPJPE & PA-MPJPE
& MPJPE & PA-MPJPE
& MPJPE & PA-MPJPE \\
\midrule
PULSE
& 76.5 & 74.1
& 199.7 & 150.7
& 554.5 & 159.6 \\
+ DopplerJEPA
& \textbf{65.0} & \textbf{60.3}
& \textbf{130.0} & \textbf{111.5}
& \textbf{484.8} & \textbf{158.5} \\
\midrule
milliMamba
& 71.4	& 69.7
& 165.4 & 133.0
& 649.9 & 173.0 \\
+ DopplerJEPA
& \textbf{60.6} & \textbf{56.7}
& \textbf{125.2} & \textbf{109.0}
& \textbf{575.1} & \textbf{162.9} \\
\bottomrule
\end{tabular}%
}
\caption{\textbf{DopplerJEPA as a plug-in for existing
pose estimators} across three benchmarks with
10\% labelled data. Our pretrained encoder replaces
each baseline's original feature extractor.}
\label{tab:plugin}
\end{table}

\paragraph{DopplerJEPA as a Plug-in.}
We evaluate the applicability of \method to existing pose
estimators by replacing the feature extractors of PULSE
and milliMamba with our pretrained encoder. As shown in
Table~\ref{tab:plugin}, \method consistently improves both
methods across all three benchmarks. Additional ablations show that replacing the encoder without pretraining
provides no consistent improvement (Supp.~F.6).

\section{Conclusion}

We presented DopplerJEPA, a self-supervised framework
that exploits real and simulated radar observations
through spatial and Doppler prediction and
Doppler-surprise-guided attention. We further demonstrated
that lightweight skeleton-based simulation is effective
for radar representation learning without detailed human
surface modelling. Experiments across three benchmarks
highlight the effectiveness of Doppler-aware predictive
learning, particularly under limited real data and
supervision. Moreover, simulation-only pretraining can
outperform real-only pretraining of matched size.

\bibliographystyle{named}
\bibliography{ijcai27}

\clearpage
\appendix

\setcounter{figure}{0}
\setcounter{table}{0}
\setcounter{equation}{0}

\renewcommand{\thefigure}{S\arabic{figure}}
\renewcommand{\thetable}{S\arabic{table}}
\renewcommand{\theequation}{S\arabic{equation}}

\section{More Implementation Details}
\label{sec:supp_imp}

\subsection{Simulation Pipeline}
\label{sec:supp_sim}

Our simulation pipeline generates radar observations for HuPR, mmRadPose, and RT-Pose using a common framework, with dataset-specific radar configurations. Each sequence is generated by sampling a scene and human motion, constructing point reflectors, synthesising radar returns, adding receiver noise, and applying the corresponding radar processing pipeline.

\paragraph{Motion and Scene Generation.}
Human motions are sampled from HDM05~\cite{hdm05} recordings with AMASS SMPL fits, divided into 10--12\,s segments and temporally rescaled to match the motion characteristics of each dataset. We use 18 Replica scenes~\cite{straub2019replica} and 179 valid radar viewpoints. Human positions, orientations, and distances are randomly sampled within predefined sensing ranges. Each sequence contains 1--3 people, subject to spatial separation and scene-intersection constraints.

\paragraph{Reflection Modelling.}
We replace detailed human meshes with sparse point reflectors distributed along skeletal bones, using approximately 166 reflectors per person at intervals of at most 3\,cm. Reflectors are displaced towards the radar to approximate visible body surfaces, with amplitudes determined by body-part dimensions, propagation distance, and antenna gain. A global amplitude factor is calibrated against mesh-based simulation. We omit human self-occlusion and inter-person occlusion to reduce computational cost.

Static background reflections are generated from scene geometry using depth-based sampling and remain fixed throughout each sequence. Unlike human reflections, background responses can therefore be computed once and reused across chirps.

\paragraph{Radar Signal Synthesis.}
We synthesise complex FMCW intermediate-frequency signals using the propagation model in the main paper. Human reflector positions are interpolated at individual chirp times, accounting for the transmitter firing schedule and preserving motion-induced Doppler phase changes. Human and environmental returns are combined, followed by complex Gaussian receiver noise. Noise levels are calibrated separately for each dataset using statistics from real radar recordings. Signal synthesis is implemented in PyTorch on the GPU.

\paragraph{Radar Processing.}
Simulated observations are processed using the same standard radar processing pipeline as the corresponding real recordings.

\paragraph{Comparison with Mesh-based Simulation.}
Figure~1 of the main paper compares radar cubes generated
under identical motion and scene conditions. In the
illustrated frame, the static background accounts for
approximately 99\% of the radar energy and is nearly
identical across both pipelines due to their shared
scene model.

\begin{figure}[htbp]
    \centering
    \includegraphics[width=\linewidth]{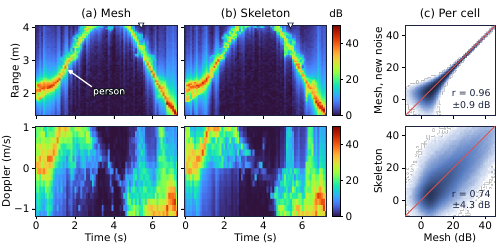}
    \caption{\textbf{Comparison of mesh- and skeleton-based
    simulation over a 7.3\,s walking sequence.}
    (a,b) Range--time and Doppler--time maps of moving
    returns, expressed in dB above the noise level.
    The zero-Doppler bin is excluded, and $\triangledown$
    marks the frame shown in Fig.~1 of the main paper.
    (c) Cell-level comparison of mesh simulation against
    itself under independent noise realisations (top)
    and against skeleton-based simulation (bottom).
    We report the median per-frame correlation $r$
    and median absolute difference $|\Delta|$.}
    \label{fig:supp_mesh_vs_skeleton}
\end{figure}

To examine the moving returns over time, we compare
both simulation pipelines over a 73-frame walking
sequence. As shown in Fig.~\ref{fig:supp_mesh_vs_skeleton}(a,b),
the skeleton-based simulation preserves the main spatial
trajectory and Doppler characteristics of the human
return, despite its simplified human representation.

We further quantify cell-level agreement, restricting
the analysis to non-zero-Doppler cells where the
noise-free mesh return exceeds the noise floor.
As shown in Fig.~\ref{fig:supp_mesh_vs_skeleton}(c),
skeleton-based simulation achieves a median per-frame
correlation of 0.74 and a median absolute difference
of 4.3\,dB, compared with 0.96 and 0.9\,dB for mesh
self-comparison under independent noise realisations.
This indicates that the simplified human representation
introduces fine-grained reflection differences beyond
those attributable to receiver noise.

Together, these results show that skeleton-based
simulation preserves the coarse spatial and Doppler
structure of human reflections without reproducing
their detailed cell-level patterns. The comparable
downstream performance in Table~3 of the main paper
further supports the use of lightweight skeletal
reflectors for self-supervised radar pretraining.

\subsection{DopplerJEPA}
\label{sec:supp_jepa}

\paragraph{Input and Tokenisation.}
Each input consists of $K{=}9$ consecutive range--azimuth--Doppler magnitude frames, normalised per frame. A per-frame 3D convolutional stem, comprising stride-2 $3\times3\times3$ convolutions with batch normalisation and GELU, maps each $4\times4$ spatial region and its Doppler spectrum to a 128-dimensional token, then augmented with learned temporal, range, and azimuth positional embeddings.

\paragraph{Encoder and Predictor.}
The context and target encoders are 4-layer Transformers with embedding dimension 128, 4 attention heads, and an MLP ratio of 4. The target encoder is updated through exponential moving averaging, with momentum increasing linearly from 0.996 to 1.0. The predictor is a 2-layer Transformer with the same embedding dimension and number of heads. We apply layer normalisation to target features and optimise a smooth-$\ell_1$ prediction loss.

\paragraph{Prediction Views.}
For spatial prediction, we mask approximately 60\% of spatial tokens using five rectangular blocks, each covering 15--25\% of the range--azimuth plane with an aspect ratio of 0.75--1.5. Masks span all temporal frames and Doppler bins. Following SparK~\cite{spark}, masked positions are excluded from sparse convolution and batch-normalisation statistics to prevent information leakage. The predictor reconstructs the latent features of masked tokens from visible tokens and positional mask embeddings.

For Doppler prediction, each Doppler spectrum is replaced by its mean value, broadcast across Doppler bins, preserving spatial magnitude while removing Doppler-resolved information. This view shares the convolutional stem but uses separate batch-normalisation layers and a learned view embedding. All tokens remain visible, and the predictor estimates their clean target representations. The spatial and Doppler prediction losses are weighted by 1.0 and 0.5, respectively.

\paragraph{Doppler Surprise.}
A lightweight prediction head, consisting of LayerNorm, a 128-dimensional hidden layer with GELU, and a linear projection, estimates the Doppler distribution from each magnitude-only prediction. The head is supervised using the KL divergence between predicted and observed Doppler distributions. Predictor features are detached before entering the head, preventing its gradients from affecting representation learning. The resulting divergence defines the Doppler-surprise score. No surprise-based attention guidance is applied during pretraining.

\paragraph{Pretraining.}
We pretrain for 15 epochs using AdamW with an initial learning rate of $3\times10^{-4}$, two warm-up epochs, cosine decay to $10^{-6}$, and weight decay of 0.05. For each labelled-data split, pretraining uses the simulated sequences together with only the corresponding labelled real sequences. The one exception is the pretraining-source study (main paper, Table~3), where real-only pretraining uses all training recordings
without labels to match the size of the simulated set.

\paragraph{Attention Guidance.}
During fine-tuning and inference, the frozen pretrained
modules $(f_\theta,g_\phi,h_\psi)$ compute Doppler
surprise $U(c,k)$ for each spatial cell and frame.
The scores are averaged across frames to obtain
$s_c$ (Eq.~(12) in the main paper), and $\rho(\cdot)$
converts them to percentile ranks in $[0,1]$ across
spatial cells within each window. Following Eq.~(14),
we add $\beta\rho(s_{c(j)})$, with $\beta=2$, to the
attention logits. The prior is applied to every
self-attention layer and head of the pose encoder.
Surprise scores are computed once per input window
and cached.

\paragraph{Fine-tuning.}

The pose encoder is initialised from the pretrained target encoder and equipped with a 2-layer deformable decoder using 4 sampling points. For multi-person estimation, we employ a DETR-style decoder with 4 queries, 2 layers, and deformable cross-attention. We fine-tune for 15 epochs using Adam with an initial learning rate of $3\times10^{-4}$, halved after epoch 6, and an encoder learning-rate multiplier of 0.3. The training objective combines mean per-joint $\ell_2$ error with a velocity loss weighted by 2 for single-person estimation, while the velocity loss is omitted for multi-person estimation as no tracking information is provided.

\section{Evaluation Benchmarks}
\label{sec:sup_dataset}

We evaluate DopplerJEPA on three public mmWave-based
human pose estimation datasets: HuPR, mmRadPose,
and RT-Pose. These benchmarks cover diverse radar configurations,
activities, and sensing environments. Following prior work~\cite{hupr,rtpose,doppler},
we use 3D pose annotations derived from synchronised cameras
(HuPR), motion capture (mmRadPose), and RGB and LiDAR (RT-Pose).
For all three benchmarks, we use the officially
released validation and test splits.
To ensure fair comparisons, we train all baselines
from scratch under a common radar signal processing
pipeline and input configuration. All hyperparameters and model checkpoints are selected
based on validation performance, with test sets used
exclusively for final evaluation.
Unless otherwise specified, all experiments use a fixed
random seed to ensure consistent comparisons. MPJPE is computed in root-relative coordinates~\cite{videopose3d} for HuPR
and mmRadPose, and in absolute
coordinates for RT-Pose to account for person localisation.

\paragraph{HuPR.}
The official HuPR~\cite{hupr} data repository contains
276 radar sequences and corresponding videos collected from six participants at 10\,Hz. The dataset covers three activity categories: static poses, standing with arm movements, and walking with arm movements. Recordings are captured using two orthogonally oriented mmWave radars, providing horizontal and vertical radar measurements.

\paragraph{mmRadPose.}
mmRadPose~\cite{mmRadPose} contains approximately 203K frames from 12 participants performing 12 movement sequences, including rehabilitation exercises and static poses. Each activity is recorded from three orientations relative to the radar ($0^\circ$, $45^\circ$, and $90^\circ$), introducing variations in viewing angles and motion patterns.

\paragraph{RT-Pose.}
RT-Pose~\cite{rtpose} contains approximately 72K frames across 240 sequences, involving 10 participants and six activity categories. The recordings cover standing and walking motions, indoor and outdoor environments, different occlusion conditions, and single- and multi-person scenarios.  Its diverse sensing conditions make it particularly suitable for evaluating robustness under challenging scenarios.

\paragraph{Radar Preprocessing.}
Real and simulated recordings are processed with the same pipeline,
which also produces the inputs for all compared methods. It
corresponds to $\mathcal{P}_D$ in Eq.~(5) of the main paper. For each
frame, we apply a range FFT over the ADC samples of each chirp, a
Doppler FFT over the chirps, and an angle FFT across the virtual
receive antennas, yielding a range--angle--Doppler (RAD) tensor. The resulting magnitude tensors are cropped to the
spatial and radial velocity ranges of interest and
normalised per frame. As the original methods employ different preprocessing
pipelines, we retrain all compared methods under a common
setting rather than directly comparing published results.

\paragraph{Low-label Setting.}
For each dataset, we sample 10\%, 25\%, and 50\% of the
training split while keeping the validation and test sets
unchanged. We restrict both real-data pretraining and
fine-tuning to the selected subset to reflect scenarios
where collecting sensor-compatible radar recordings
and obtaining pose annotations are both costly.
We sample complete recording units rather than individual
frames to preserve temporal continuity. The subsets are
nested, generated using a fixed random seed, and shared
across all methods. The full validation set is used for
hyperparameter and checkpoint selection across all label
fractions.

\paragraph{Multi-Person Setting.}
For multi-person pose estimation, we follow the evaluation protocol of prior work~\cite{retr,doppler}, using nearest-neighbour pose matching to associate predicted poses with ground-truth poses.

\section{Adaptation of mmWave-Based Baselines}
\label{sec:sup_apdaption}

We build upon the official implementations of all compared
methods. To ensure consistent sensing conditions across
datasets, we adopt a common single-view range--azimuth--Doppler
representation, excluding additional views and elevation
information where available. This may disadvantage methods
originally designed to exploit multi-view or volumetric
observations. We therefore evaluate all methods under the
same input constraints, adapting their input modules and
prediction heads where necessary.

\paragraph{HRRadarPose.}
HRRadarPose~\cite{rtpose} extends HRNet with 3D
convolutions to extract high-resolution volumetric
features from 4D radar tensors. Following prior
work~\cite{pham2026two}, we adapt it to multi-frame
inputs by treating time as channels and reducing
the spatial representation from 3D to 2D.

\paragraph{RETR.}
RETR~\cite{retr} extends DETR for multi-view radar
object detection and segmentation, using transformer
attention to associate horizontal and vertical radar
features. We retain its horizontal range--azimuth
branch for single-view processing, stack consecutive
frames along the channel dimension, and adapt its
prediction output for 3D human pose estimation.

\paragraph{CPFormer.}
CPFormer~\cite{chen2025cpformer} performs multi-person
pose estimation using a dual-stream hierarchical
Transformer with spatiotemporal feature extraction
and cross-view attention. We adapt it to our
single-view setting by retaining one view-specific
branch and removing the cross-view attention module.

\paragraph{milliMamba.}
milliMamba~\cite{millimamba} combines a cross-view
Mamba encoder with a spatiotemporal cross-attention
(STCA) decoder for multi-frame 2D pose estimation.
We remove the cross-view fusion while retaining
the single-view Mamba encoder and STCA decoder,
adapting the output to 3D joint prediction.

\paragraph{PULSE.}
PULSE~\cite{doppler} uses confidence-aware Doppler
prompts to guide spatial pose estimation and improve
temporal stability. We directly adopt its multi-frame variant,
which aggregates Doppler information across
consecutive frames.

\paragraph{MAEPose.}
MAEPose~\cite{wei2026maepose} employs masked autoencoding to learn spatiotemporal representations from range--Doppler radar videos, followed by a heatmap-based pose decoder. We adapt its input representation from range--Doppler
videos to range--angle--Doppler tensors while
retaining its masked-autoencoding pretraining strategy.

\section{Efficiency Evaluation}
\label{sec:sup_efficiency}
We compare the computational cost of all methods on Table \ref{tab:efficiency}.

\begin{table}[t]
\small
\centering
\caption{Efficiency on the HuPR input (one 9-frame RAD window,
$64{\times}64{\times}16$). Latency is the
median of 300 batch-1 forward passes on an RTX~3050. For our method,
all three numbers include the frozen scoring pass that produces the
attention prior.}
\label{tab:efficiency}
\begin{tabular}{lccc}
\toprule
Method & GFLOPs & Params (M) & Latency (ms) \\
\midrule
HRRadarPose        & 0.27  & 1.23  & 9.2  \\
RETR                & 1.69  & 38.22 & 24.0 \\
CPFormer & 0.59  & 3.80  & 7.9  \\
milliMamba     & 53.40 & 6.80  & 20.7 \\
PULSE            & 2.19  & 1.33  & 4.8  \\
MAEPose    & 19.46 & 6.48  & 7.9  \\
\midrule
Ours                             & 23.60 & 3.97  & 9.5  \\
\bottomrule
\end{tabular}
\end{table}

For our method, the reported cost includes the frozen pretrained encoder that
scores every cell to produce the  Doppler-Surprise-Guided attention at inference. 

Our method needs more operations than most baselines because both of its
encoders attend over all $9{\times}16{\times}16{=}2304$ space--time tokens.
These dense matrix products map well to GPU hardware, however: its latency of
9.5\,ms is lower than that of milliMamba (20.7\,ms) and RETR (24.0\,ms) and on
par with HRRadarPose (9.2\,ms), while it uses roughly $10{\times}$ fewer
parameters than RETR. At about 105 windows per second, it runs well above the
radar frame rate.

\section{RT-Pose Single-Person and Multi-Person Performance Breakdown}
\label{sec:sup_rtpose_breakdown}

\begin{table*}[t]
\centering
\small
\setlength{\tabcolsep}{8pt}
\begin{tabular}{@{}lcccc@{}}
\toprule
& \multicolumn{2}{c}{Single-Person}
& \multicolumn{2}{c}{Multi-Person} \\
\cmidrule(lr){2-3}
\cmidrule(l){4-5}
\textbf{Method}
& \textbf{MPJPE $\downarrow$}
& \textbf{PA-MPJPE $\downarrow$}
& \textbf{MPJPE $\downarrow$}
& \textbf{PA-MPJPE $\downarrow$} \\
\midrule
\multicolumn{5}{@{}l}{\emph{Supervised Methods}} \\
HRRadarPose~\cite{rtpose}
& 185.1 & 100.7 & 227.7 & 117.3 \\
RETR~\cite{retr}
& 176.6 & 97.8 & 267.2 & 122.4 \\
CPFormer~\cite{chen2025cpformer}
& 186.4 & 102.9 & 268.9 & 118.8 \\
PULSE~\cite{doppler}
& 169.4 & \textbf{86.9}
& 230.3 & \textbf{99.2} \\
milliMamba~\cite{millimamba}
& \underline{165.9} & 93.4 
& \underline{209.5} & 112.1 \\
\midrule
\multicolumn{5}{@{}l}{\emph{Self-Supervised Methods}} \\
MAEPose~\cite{wei2026maepose} (real)
& 201.5 & 90.9 & 311.0 & 107.5 \\
\textbf{\method{} (real)}
& 177.3 & 97.1 & 220.5 & 107.0 \\
\textbf{\method{} (sim+real)}
& \textbf{165.3} & \underline{87.6}
& \textbf{202.6} & \underline{103.3} \\
\bottomrule
\end{tabular}
\caption{\textbf{Single-person and multi-person performance on RT-Pose.}
Test MPJPE and PA-MPJPE are reported in mm.
Single- and multi-person are defined per frame by the number of annotated
persons.
Best results are in \textbf{bold} and second-best results
are \underline{underlined}.}
\label{tab:rtpose_breakdown}
\end{table*}

We evaluate \method on the single-person and multi-person
subsets of RT-Pose (Table~\ref{tab:rtpose_breakdown}).
Our method achieves the lowest MPJPE and second-lowest
PA-MPJPE on both subsets, with more pronounced MPJPE
improvements in multi-person scenes.

\paragraph{Mean-pose Baseline.}
Across label fractions, the mean-pose baseline yields
approximately 1.41\,m MPJPE and 139--142\,mm PA-MPJPE.
With 10\% labelled data, DopplerJEPA improves over
milliMamba in both metrics, but its PA-MPJPE remains
above the mean-pose baseline. With 25\% labelled data,
DopplerJEPA achieves 126.4\,mm PA-MPJPE, surpassing
the mean-pose baseline, whereas milliMamba remains above
it at 146.6\,mm. With full annotations, DopplerJEPA
achieves 93.0\,mm PA-MPJPE.

\section{Additional Ablations and Analysis}
\label{sec:sup_ablation}

\subsection{Analysis of Doppler-Surprise Guidance}
\label{sec:sup_joint_analysis}

\paragraph{Spatial Selectivity of Attention Guidance.}
We investigate how different attention-guidance maps
rank human body regions relative to background reflections
and static clutter, as well as moving limbs relative to
the torso. On the mmRadPose test set, we identify body
cells by projecting ground-truth joints onto the
range--azimuth plane. Clutter cells are defined as
high-energy background cells. For each pair of cell
groups, we compute the area under the ROC curve (AUC)
within each window and average the results across
test windows.

\begin{table}[t]
\centering
\small
\setlength{\tabcolsep}{5pt}
\begin{tabular}{lccc}
\toprule
\textbf{Map}
& \shortstack{\textbf{Body vs.}\\\textbf{Background}}
& \shortstack{\textbf{Body vs.}\\\textbf{Clutter}}
& \shortstack{\textbf{Moving Limb}\\\textbf{vs. Torso}} \\
\midrule
$I$                & 0.10 & 0.01 & 0.69 \\
$V$                & 0.80 & 0.99 & 0.39 \\
$E$                & 0.93 & 0.60 & 0.28 \\
$E_{\mathrm{dop}}$ & 0.98 & 0.97 & 0.23 \\
$M$                & 0.90 & 0.81 & 0.40 \\
$U$ (Ours)         & 0.96 & 0.95 & 0.50 \\
\bottomrule
\end{tabular}
\caption{\textbf{Spatial selectivity of attention-guidance
maps} on mmRadPose. Values denote the mean pairwise AUC
across test windows. Higher values indicate better body
separation from background or static clutter, while 0.5
indicates balanced ranking between moving limbs and torso.}
\label{tab:map_selectivity}
\end{table}

As shown in Table~\ref{tab:map_selectivity}, energy-based
maps ($E$ and $E_{\mathrm{dop}}$) effectively distinguish
body regions from the background but tend to favour
the torso over moving limbs. Conversely, spectral
information ($I$) favours moving limbs but exhibits poor
body--background separation. Radial velocity ($V$)
effectively separates body regions from static clutter
but exhibits weaker body--background separation.
Mean-spectrum divergence ($M$) also favours the torso
and provides weaker body separation than Doppler surprise.

Doppler surprise combines strong separation of body
regions from both background and static clutter with
balanced ranking between moving limbs and the torso.
Although $E_{\mathrm{dop}}$ achieves slightly better body
separation, it exhibits a stronger preference for the
torso (moving-limb versus torso AUC of 0.23 vs.~0.50).

\paragraph{Effect on Pose Estimation.}
We further compare Doppler surprise with signal energy
and radial velocity on mmRadPose with 10\% labelled data.
All variants share the same pretrained encoder and
fine-tuning protocol, differing only in attention guidance.

\begin{table}[t]
\centering
\small
\setlength{\tabcolsep}{6pt}
\begin{tabular}{lcc}
\toprule
\textbf{Attention Guidance} & \textbf{MPJPE}
& \textbf{PA-MPJPE} \\
\midrule
Without attention prior       & 123.5 & 100.6 \\
Signal energy ($E$)           & 121.6 & 99.0 \\
Radial velocity ($V$)         & 131.7 & 113.9 \\
Doppler surprise ($U$, ours)  & \textbf{113.3} & \textbf{97.8} \\
\bottomrule
\end{tabular}
\caption{\textbf{Effect of attention guidance on mmRadPose}
with 10\% labelled training data.}
\label{tab:prior_mmradpose}
\end{table}

As shown in Table~\ref{tab:prior_mmradpose}, Doppler
surprise achieves the lowest MPJPE, reducing the error
by 10.2\,mm relative to the no-prior baseline and
8.3\,mm relative to energy-based guidance. Signal energy
also improves both metrics.
In contrast, velocity-based guidance increases both
errors, suggesting that motion magnitude alone is
insufficient for effective attention guidance.

\begin{figure}[t]
\centering
\includegraphics[width=\columnwidth]{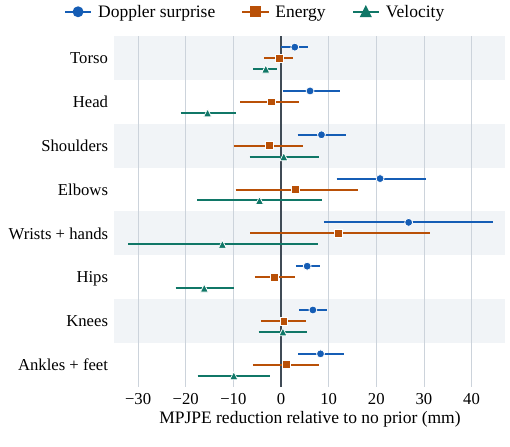}
\caption{\textbf{Joint-level improvements from different
attention priors} on mmRadPose with 10\% labelled data.
Positive values indicate MPJPE reductions relative to
the model without attention guidance. Horizontal lines
denote 95\% confidence intervals obtained by bootstrapping
test recordings.}
\label{fig:joint_group_gain}
\end{figure}

\paragraph{Joint-Level Analysis.}
Figure~\ref{fig:joint_group_gain} compares MPJPE
reductions relative to the no-prior baseline across
different joint groups. Doppler surprise achieves the
largest gains across all eight groups, with 95\% bootstrap
confidence intervals consistently above zero. The largest
improvements occur at the wrists and hands (26.8\,mm)
and elbows (20.8\,mm).

Energy-based guidance also yields gains at the wrists
and hands (12.1\,mm), although its confidence intervals
overlap zero across all joint groups. Velocity-based
guidance increases errors in six of the eight groups.
Despite effectively distinguishing body regions from
static clutter, its weaker body--background separation
(AUC of 0.80, Table~\ref{tab:map_selectivity}) may partly
explain its poorer downstream performance. Overall,
Doppler surprise provides more consistent improvements
across body regions than either signal energy or motion
magnitude.

\subsection{Effect of Simulated Data on Supervised Methods}
\label{sec:sup_sim_supervised}

\begin{table}[t]
\centering
\small
\setlength{\tabcolsep}{4pt}
\begin{tabular}{llcc}
\toprule
\textbf{Labels} & \textbf{Training Data}
& \textbf{HuPR} & \textbf{mmRadPose} \\
\midrule
\multirow{3}{*}{100\%}
& Real only       & \textbf{44.3 / 42.0}
                  & \textbf{74.3 / 62.0} \\
& Real + Mesh     & 46.5 / 44.0 & 77.8 / 67.6 \\
& Real + Skeleton & 46.7 / 44.6 & 79.0 / 68.0 \\
\midrule
\multirow{3}{*}{10\%}
& Real only       & 71.4 / 69.7 & 165.4 / 133.0 \\
& Real + Mesh     & \textbf{64.5 / 61.9} & \textbf{129.9 / 115.9} \\
& Real + Skeleton & 68.1 / 65.3
                  & 130.7 / 116.0 \\
\bottomrule
\end{tabular}
\caption{\textbf{Effect of simulated data on supervised
training.} milliMamba trained from scratch on HuPR and
mmRadPose with 10\% and 100\% labelled data.
Results are reported as MPJPE / PA-MPJPE (mm).}
\label{tab:sim_supervised}
\end{table}

We investigate whether simulated radar data also benefits
supervised learning. We train milliMamba from scratch on
real data alone or augmented with mesh- or skeleton-based
simulated data, using the same training protocol across
settings.

As shown in Table~\ref{tab:sim_supervised}, both simulation
variants improve performance under limited supervision.
With 10\% labelled data, mesh and skeleton simulation reduce
MPJPE from 71.4\,mm to 64.5 and 68.1\,mm on HuPR, and from
165.4\,mm to 129.9 and 130.7\,mm on mmRadPose, respectively.
However, neither simulation variant improves performance
with full annotations.

Despite these improvements, \method achieves lower MPJPE
than the best simulation-augmented milliMamba by 5.4 and
16.6\,mm on HuPR and mmRadPose, respectively, under limited
supervision. These results highlight the benefits of
Doppler-aware predictive learning beyond direct supervised
training with simulated data.

\subsection{Effect of Simulation Size}
\label{sec:sim_size}

We investigate the effect of simulated pretraining data volume on downstream pose estimation. We vary the number of simulated samples from 75K to 400K, alongside a real-only baseline without simulated data.

\begin{figure}[t]
\centering
\begin{tikzpicture}
\begin{groupplot}[
    group style={
        group size=1 by 3,
        vertical sep=0.55cm
    },
    width=0.95\columnwidth,
    height=3.7cm,
    xmin=0, xmax=400,
    xtick={0,150,300,400},
    tick label style={font=\scriptsize},
    title style={font=\scriptsize},
    ylabel style={font=\scriptsize},
    grid=major,
    grid style={gray!15}
]

\nextgroupplot[
    title={HuPR},
    xticklabels=\empty,
    legend style={
        font=\tiny,
        draw=none,
        at={(1,1)},
        anchor=north east
    }
]
\addplot[blue,mark=*] coordinates {
(0,69.0)(75,60.8)(138.528,59.0)(300,59.1)(400,59.3)};
\addlegendentry{MPJPE}
\addplot[red,dashed,mark=square*] coordinates {
(0,65.6)(75,57.4)(138.528,55.8)(300,55.6)(400,56.0)};
\addlegendentry{PA-MPJPE}

\nextgroupplot[
    title={mmRadPose},
    xticklabels=\empty
]
\addplot[blue,mark=*] coordinates {
(0,162.1)(75,150.6)(134.296,126.1)(300,113.3)(400,110.2)};
\addplot[red,dashed,mark=square*] coordinates {
(0,140.5)(75,131.7)(134.296,107.1)(300,97.8)(400,96.5)};

\nextgroupplot[
    title={RT-Pose},
    xlabel={Simulated samples (K)},
    xlabel style={font=\scriptsize}
]
% \addplot[blue,mark=*] coordinates {
% (0,628.8)(75,611.5)(150,487.5)(300,441.6)(400,430.7)};
% \addplot[red,dashed,mark=square*] coordinates {
% (0,302.9)(75,287.3)(150,273.5)(300,270.1)(400,268.4)};

\addplot[blue,mark=*] coordinates {
(0,628.8)(75,611.5)(150,487.5)(300,441.6)(400,430.7)};
\addplot[red,dashed,mark=square*] coordinates {
(0,160.7)(75,149.4)(150,153.2)(300,156.8)(400,152.7)};

\end{groupplot}
\end{tikzpicture}
\caption{\textbf{Effect of simulated pretraining data size.}
Test MPJPE and PA-MPJPE (mm) on three benchmarks with
10\% labelled data, using the full DopplerJEPA with
the attention prior. The point at 0 is real-only
pretraining on the labelled split.}
\label{fig:sim_size}
\end{figure}
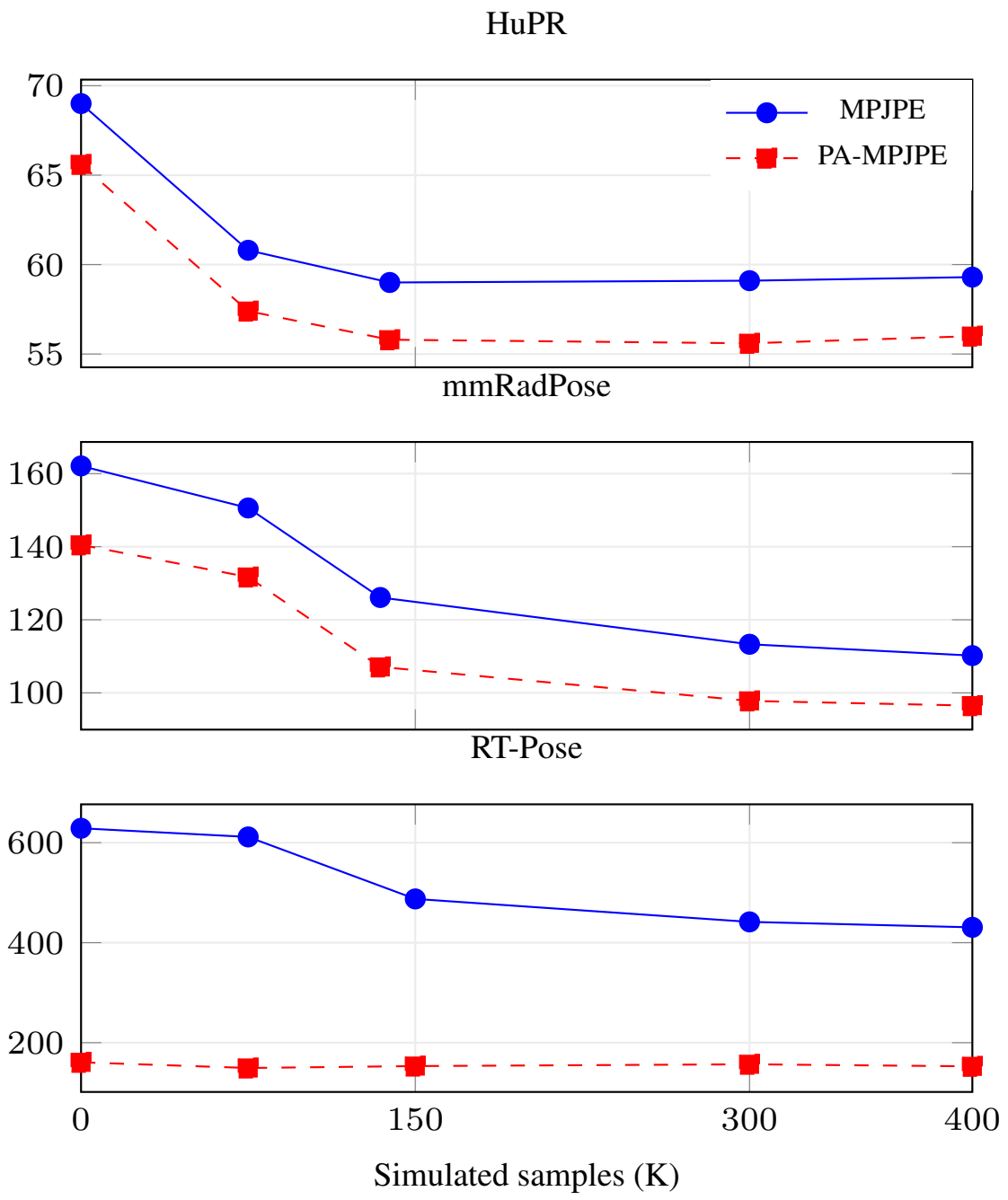

As shown in \cref{fig:sim_size}, simulated pretraining
improves performance across all three benchmarks.
HuPR shows diminishing gains beyond 150K samples,
whereas mmRadPose and RT-Pose continue to benefit
from larger simulation datasets. These differences
suggest that the optimal pretraining data volume
may depend on the diversity of the target benchmark.

\subsection{Ablation of Simulation Components}

We assess the contribution of receiver noise,
environmental reflections, and Doppler information
by removing each component while keeping all other
settings fixed. For the first two variants, we
re-render the same scenes without noise or
environmental reflections.

To remove cell-specific Doppler information, we
replace each range--azimuth cell's spectrum with
a fixed dataset-level profile while preserving its
total spectral energy. Given the simulated radar
magnitude $X_t(r,a,d)$, we construct 
\begin{equation}
\begin{aligned}
\tilde{X}_t(r,a,d)
&= \|X_t(r,a,\cdot)\|_2\,p(d),\\
p(d)
&= \sqrt{
\frac{\sum_{t,r,a} X_t(r,a,d)^2}
{\sum_{t,r,a,d'} X_t(r,a,d')^2}
}.
\end{aligned}
\end{equation}
Here, $p(d)$ is the normalised dataset-level
Doppler power profile, including the static bin.
This preserves spatial energy and aggregate Doppler
statistics while removing cell-specific spectral
signatures. Real pretraining and fine-tuning data
remain unchanged.

As shown in Table \ref{tab:abl_sim}, removing
any component degrades performance. Removing
cell-specific Doppler information has the largest
effect, increasing MPJPE by 23.7\,mm. Removing
noise or environmental reflections also increases
errors, suggesting that these components contribute
to effective representation learning.

\begin{table}[t]
\centering
\small
\setlength{\tabcolsep}{9pt}
\begin{tabular}{lcc}
\toprule
\textbf{Simulation}
& \textbf{MPJPE}
& \textbf{PA-MPJPE} \\
\midrule
Full simulation  & \textbf{62.9} & \textbf{59.5} \\
w/o Noise        & 67.1 & 62.7 \\
w/o Environment  & 66.5 & 64.1 \\
w/o Cell-specific Doppler     & 86.6 & 84.2 \\
\bottomrule
\end{tabular}
\caption{\textbf{Ablation of simulation components}
on HuPR with 10\% labelled data. Each variant
removes one component from the simulated
pretraining data while keeping all other settings fixed.}
\label{tab:abl_sim}
\end{table}

\subsection{Comparison of Pretraining Strategies}

\begin{table}[t]
\centering
\small
\setlength{\tabcolsep}{4pt}
\begin{tabular}{lcccc}
\toprule
\multirow{2}{*}{\textbf{Pretraining}}
& \multicolumn{2}{c}{\textbf{Real + Skeleton}}
& \multicolumn{2}{c}{\textbf{Real + Mesh}} \\
\cmidrule(lr){2-3}
\cmidrule(lr){4-5}
& MPJPE & PA-MPJPE
& MPJPE & PA-MPJPE \\
\midrule
Supervised & 69.9 & 66.5 & 66.7 & 64.1 \\
Standard JEPA & 66.8 & 62.5 & 67.0 & 63.1 \\
MAE           & 74.3 & 72.5 & 74.3 & 72.7 \\
DopplerJEPA   & \textbf{62.9} & \textbf{59.5} & \textbf{61.9} & \textbf{58.2} \\
\bottomrule
\end{tabular}
\caption{\textbf{Comparison of pretraining strategies}
on HuPR with 10\% labelled data using skeleton- and mesh-based
simulated data. All methods share the same encoder architecture
and fine-tuning protocol, without attention guidance.}
\label{tab:ssl}
\end{table}

We compare DopplerJEPA with standard JEPA, masked
autoencoding (MAE), and supervised pretraining under two
configurations: real data combined with either skeleton-
or mesh-based simulated data. For supervised pretraining,
we train the encoder and pose decoder jointly on real and
simulated data before fine-tuning on real data. Within
each configuration, all methods share the same encoder
architecture, pretraining data, and fine-tuning protocol.
Attention guidance is disabled to isolate the effect of
the pretraining strategy.

As shown in Table~\ref{tab:ssl}, DopplerJEPA consistently
outperforms standard JEPA and MAE, reducing MPJPE over
standard JEPA by 3.9\,mm and 5.1\,mm with skeleton- and
mesh-based simulation, respectively. MAE yields higher
MPJPE than training from scratch (74.3 vs.~70.2\,mm)
under both configurations, suggesting that the benefits
of self-supervised pretraining depend on the choice of
pretraining objective.

Moreover, skeleton-based simulation achieves comparable
performance to mesh-based simulation across all evaluated
self-supervised pretraining strategies. These results
suggest that the benefits of Doppler-aware predictive
learning hold across both simulation approaches and that
lightweight skeleton-based simulation is effective beyond
our proposed pretraining framework.

\subsection{Effect of Pretraining in Plug-in Models}
\label{sec:sup_plugin}

\begin{table}[t]
\centering
\small
\setlength{\tabcolsep}{4pt}
\begin{tabular}{lcccc}
\toprule
\multirow{2}{*}{\textbf{Encoder}}
& \multicolumn{2}{c}{\textbf{PULSE}}
& \multicolumn{2}{c}{\textbf{milliMamba}} \\
\cmidrule(lr){2-3}
\cmidrule(lr){4-5}
& MPJPE & PA-MPJPE & MPJPE & PA-MPJPE \\
\midrule
Original      & 76.5 & 74.1 & 71.4 & 69.7 \\
Random init.  & 76.8 & 74.0 & 70.2 & 68.2 \\
Pretrained    & \textbf{65.0} & \textbf{60.3}
              & \textbf{60.6} & \textbf{56.7} \\
\bottomrule
\end{tabular}
\caption{\textbf{Effect of encoder initialisation in plug-in
models} on HuPR with 10\% labelled data. Randomly initialised
and pretrained variants share the same architecture.}
\label{tab:plugin_control}
\end{table}

We examine whether the plug-in improvements arise from
encoder architecture or pretraining. As shown in
Table~\ref{tab:plugin_control}, randomly initialised encoders do not consistently
improve performance, whereas pretraining reduces
MPJPE by 11.8 and 9.6\,mm for PULSE and
milliMamba, respectively.

\subsection{Sensitivity to Prior Strength $\beta$}
\label{sec:sub_beta}

\begin{table}[t]
\centering
\small
\setlength{\tabcolsep}{7pt}
\begin{tabular}{lccc}
\toprule
\textbf{Attention prior}
& $\beta = 1$
& $\beta = 2$
& $\beta = 4$ \\
\midrule
$E$                      & 63.4 / 60.3 &  63.2 / 60.2 & 66.0 / 62.7 \\
$V$     & 66.2 / 62.6 & 63.7 / 60.5 & 64.1 / 60.5 \\
$U$ (Ours)                                 & \textbf{60.4 / 56.8} & \textbf{59.1 / 55.6} & \textbf{60.8 / 57.1} \\
\midrule
No prior ($\beta = 0$)                   & \multicolumn{3}{c}{62.9 / 59.5} \\
\bottomrule
\end{tabular}
\caption{\textbf{Sensitivity to the prior strength $\beta$ on HuPR (10\% labels).}
Results are reported as MPJPE / PA-MPJPE
(mm, lower is better). All rows fine-tune the same pretrained encoder;
only the score used as attention prior and its strength change.}
\label{tab:beta_sweep}
\end{table}

We evaluate Doppler surprise and two alternative
attention priors across $\beta\in\{1,2,4\}$.
As shown in Table \ref{tab:beta_sweep}, Doppler
surprise consistently improves over the no-prior
baseline, achieving MPJPE reductions of 2.1--3.8\,mm.
In contrast, neither signal energy nor radial
velocity improves performance at any tested strength.
These results demonstrate that the advantage of
Doppler surprise is robust to the choice of
prior strength.

\subsection{Attention Guidance Across Fine-tuning Seeds}
\label{sec:sup_seeds}

\begin{table}[t]
\centering
\small
\setlength{\tabcolsep}{4pt}
\begin{tabular}{lcccc}
\toprule
& \textbf{Seed 0} & \textbf{Seed 1} & \textbf{Seed 2}
& \textbf{Mean $\pm$ std} \\
\midrule
\multicolumn{5}{l}{\emph{MPJPE}} \\
Without attention prior & 62.9 & 63.9 & 64.3 & $63.7 \pm 0.7$ \\
Mean spectrum ($M$)     & 64.9 & 65.7 & 65.2 & $65.3 \pm 0.4$ \\
Surprise (shuffled)     & 63.7 & 64.5 & 64.5 & $64.2 \pm 0.5$ \\
Doppler surprise ($U$)  & \textbf{59.1} & \textbf{61.1} & \textbf{61.7} & $\mathbf{60.6 \pm 1.4}$ \\
Gain                    & 3.8  & 2.8  & 2.6  & $3.1 \pm 0.6$ \\
\midrule
\multicolumn{5}{l}{\emph{PA-MPJPE}} \\
Without attention prior & 59.5 & 61.2 & 61.2 & $60.6 \pm 1.0$ \\
Mean spectrum ($M$)     & 62.3 & 62.1 & 63.1 & $62.5 \pm 0.5$ \\
Surprise (shuffled)     & 60.1 & 60.9 & 61.7 & $60.9 \pm 0.8$ \\
Doppler surprise ($U$)  & \textbf{55.6} & \textbf{57.7} & \textbf{58.4} & $\mathbf{57.2 \pm 1.5}$ \\
Gain                    & 3.9  & 3.5  & 2.8  & $3.4 \pm 0.6$ \\
\bottomrule
\end{tabular}
\caption{\textbf{Attention guidance across fine-tuning seeds}
on HuPR with 10\% labelled data (mm). All runs fine-tune the
same pretrained encoder. $M$ replaces the predicted Doppler
profile with the average profile of the pretraining data.
Gain denotes the error reduction of Doppler surprise relative
to the no-prior baseline.}
\label{tab:seeds}
\end{table}

To assess the reliability of the attention-prior gain,
we repeat fine-tuning with three seeds from the same pretrained
encoder. We additionally evaluate two controls. First, to test
whether conditional Doppler prediction is necessary, the
mean-spectrum prior $M=\KL{p_t}{\bar{p}}$ replaces the predicted
profile $q_t$ with the average Doppler profile $\bar{p}$ of the
pretraining data. Second, we apply a stratified shuffle of
Doppler surprise, partitioning the spatial grid into four
range bands and four energy quartiles within each band.
Surprise scores are permuted only within each group, preserving
their distribution conditioned on range and energy while
disrupting their spatial correspondence. Each input window
uses a fixed permutation, with the same shuffling protocol
applied during fine-tuning and inference.

As shown in Table~\ref{tab:seeds}, Doppler surprise reduces
error across all three seeds, with mean gains of
$3.1 \pm 0.6$\,mm MPJPE and $3.4 \pm 0.6$\,mm PA-MPJPE.
In contrast, the mean-spectrum prior increases both errors
relative to the no-prior baseline on every seed, indicating
that the gain depends on conditional Doppler prediction rather
than deviation from a fixed reference. The shuffled prior also
provides no improvement on average, suggesting that
the spatial correspondence of surprise scores is important
beyond their association with range and signal energy.
All single-run results use seed 0, which was fixed before
conducting the experiments; it gives the lowest MPJPE of the
three seeds for every configuration in Table~\ref{tab:seeds}.

\subsection{Sensitivity to Loss Weights}

We investigate the sensitivity of DopplerJEPA to the Doppler prediction loss weight $\lambda_{mag}$, which balances the Doppler-masked and spatial prediction objectives. We vary $\lambda_{mag}$ while keeping all other settings fixed.

\begin{table}[t]
\centering
\small
\setlength{\tabcolsep}{10pt}
\begin{tabular}{lcc}
\toprule
\textbf{Weight $\lambda_{mag}$}
& \textbf{MPJPE}
& \textbf{PA-MPJPE} \\
\midrule
0.1           & 61.4 & 57.3 \\
0.5 (default) & \textbf{59.1} & \textbf{55.6} \\
1.0           & 60.3 & 56.6 \\
\bottomrule
\end{tabular}
\caption{\textbf{Sensitivity to the magnitude-only
prediction loss weight} on HuPR with 10\% labelled
data, using the full model with attention guidance.
Results are reported in mm.}
\label{tab:loss_weight}
\end{table}

As shown in Table \ref{tab:loss_weight}, $\lambda_{mag}=0.5$ achieves the best performance, with 59.1\,mm MPJPE and 55.6\,mm PA-MPJPE. Both smaller and larger weights degrade accuracy, suggesting that balancing spatial and Doppler prediction is important for learning effective radar representations.

\subsection{Effect of Fine-tuning Learning Rate}

We investigate the effect of the pretrained encoder's learning rate during fine-tuning on HuPR with 10\% labelled data. The encoder learning rate is scaled by $\lambda$ relative to the pose head learning rate, while all other settings remain fixed.

\begin{table}[t]
\centering
\small
\setlength{\tabcolsep}{10pt}
\begin{tabular}{lcc}
\toprule
$\lambda$ & MPJPE & PA-MPJPE \\
\midrule
0.1 & 64.6 & 59.4 \\
0.3 & \textbf{59.1} & \textbf{55.6} \\
1.0 & 60.6 & 58.5 \\
\bottomrule
\end{tabular}
\caption{\textbf{Effect of the encoder fine-tuning learning rate}
on HuPR with 10\% labelled data. The encoder learning
rate is scaled by $\lambda$ relative to the pose head
learning rate ($3\times10^{-4}$).}
\label{tab:ft_lr}
\end{table}

As shown in Table \ref{tab:ft_lr}, $\lambda=0.3$ achieves the best performance, with 59.1\,mm MPJPE and 55.6\,mm PA-MPJPE. A smaller learning rate ($\lambda=0.1$) limits adaptation, while using the same learning rate as the pose head ($\lambda=1.0$) also degrades performance. These results suggest that a reduced encoder learning rate provides a better balance between preserving pretrained representations and adapting them to downstream pose estimation.

\subsection{Effect of Predictive Tasks}

\begin{table}[t]
\centering
\small
\setlength{\tabcolsep}{9pt}
\begin{tabular}{ccccc}
\toprule
\textbf{Spa} & \textbf{Temp}
& \textbf{Dopp}
& \textbf{MPJPE}
& \textbf{PA-MPJPE} \\
\midrule
\checkmark & --         & --         & 66.8 & 62.5 \\   % spatial only, 87238, ep 8
\checkmark & \checkmark & --         & 71.1 & 70.0 \\   % no Doppler, 67281, ep 14
\checkmark & --         & \checkmark & 62.9 & 59.5 \\   % no temporal, 67279, ep 8
\checkmark & \checkmark & \checkmark & 65.2 & 62.6 \\   % full three-pass, 65455, ep 4
\bottomrule
\end{tabular}
\caption{\textbf{Ablation of pretraining objectives}
on HuPR with 10\% labelled training data.
Spatial prediction is enabled in all configurations.  Doppler-Surprise-Guided is disabled.}
\label{tab:ablation_masking}
\end{table}

We investigate the contributions of spatial,
temporal, and Doppler prediction, using spatial
prediction as the baseline. For temporal prediction,
we mask six consecutive frames at a randomly
sampled position within each nine-frame clip.
Unlike spatial masking, which removes the same
spatial cells across all frames, temporal masking
removes all spatial cells within selected frames
(six out of nine consecutive frames).
The model must therefore infer the missing
latent representations from the remaining
temporal context. To isolate the effects of
the predictive objectives, the Doppler-surprise
attention prior is disabled in all configurations.

As shown in Table \ref{tab:ablation_masking}, adding
Doppler prediction to spatial prediction reduces
MPJPE from 66.8 to 62.9\,mm and PA-MPJPE
from 62.5 to 59.5\,mm, demonstrating the benefit of incorporating the
complementary Doppler prediction objective. In contrast, adding temporal
prediction alone increases both errors.
Combining all three objectives also degrades
performance compared with spatial and Doppler
prediction alone, increasing MPJPE from 62.9
to 65.2\,mm and PA-MPJPE from 59.5 to
62.6\,mm. Given these results and the additional
computational cost of temporal prediction,
we adopt spatial and Doppler prediction in
our final framework.

\subsection{Effect of Input Sequence Length}

We investigate the effect of temporal context by varying the number of input frames $K$ on HuPR with 10\% labelled data. We compare DopplerJEPA with milliMamba under the same sequence lengths.

\begin{table}[t]
\centering
\small
\setlength{\tabcolsep}{6pt}
\begin{tabular}{lcccc}
\toprule
& \multicolumn{2}{c}{\textbf{milliMamba}}
& \multicolumn{2}{c}{\textbf{Ours}} \\
\cmidrule(lr){2-3}
\cmidrule(lr){4-5}
\textbf{Frames $K$}
& \textbf{MPJPE} & \textbf{PA-MPJPE}
& \textbf{MPJPE} & \textbf{PA-MPJPE} \\
\midrule
5  & 71.2 & 68.6 & 61.9 & 60.6 \\
9  & 71.4 & 69.7
   & 59.1 & 55.6 \\
17 & 71.8 & 71.0 & 61.2 & 56.3 \\
\bottomrule
\end{tabular}
\caption{\textbf{Effect of input sequence length}
on HuPR with 10\% labelled data.
Results are reported in mm.}
\label{tab:seq_length}
\end{table}

As shown in Table \ref{tab:seq_length}, DopplerJEPA achieves its
best performance at $K=9$, while milliMamba
performs best at $K=5$. Increasing the sequence
length to 17 frames does not improve either
method. DopplerJEPA consistently outperforms
milliMamba across all tested sequence lengths,
demonstrating its effectiveness under varying
temporal contexts.

\begin{figure*}[t]
\centering
\includegraphics[width=\textwidth]{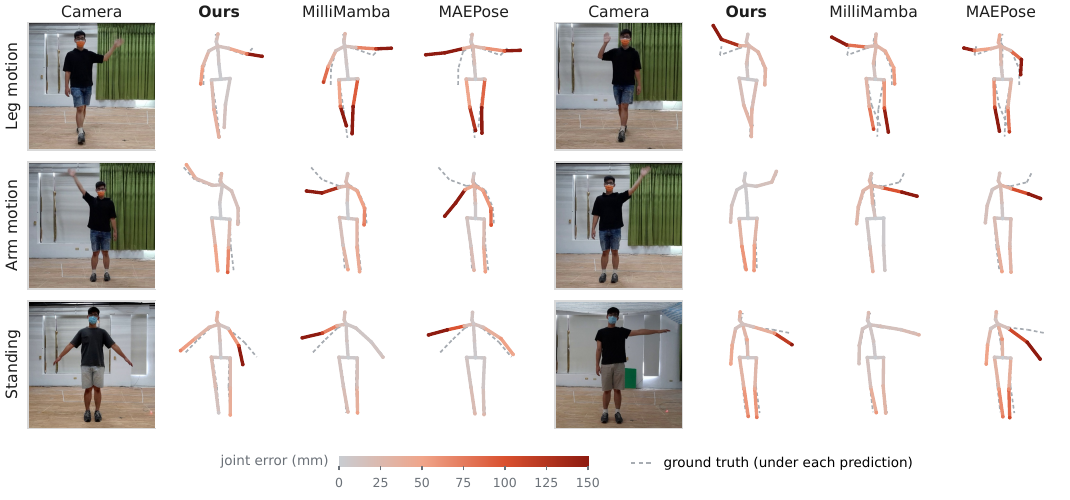}
\caption{\textbf{Qualitative comparison on HuPR}
with 100\% labelled data. The dashed skeleton denotes
the ground truth, while predicted bones are coloured
according to joint error. Examples illustrate different
body configurations and motion patterns.}
\label{fig:qual}
\end{figure*}

\section{Qualitative Results}
\label{sec:sup_visualization}

Figure~\ref{fig:qual} compares our method with
milliMamba and MAEPose across different poses
and motion patterns. Our method produces more
accurate pose reconstructions in the illustrated
leg- and arm-motion examples, where the baselines
exhibit larger deviations from the ground truth.
These examples illustrate the ability
of the learned representations to support accurate
pose estimation across different body configurations.

\end{document}